\documentclass[letterpaper]{article} 
\usepackage[preprint]{aaai2027}  
\usepackage[hyphens]{url}  
\usepackage{graphicx} 
\usepackage{natbib}  
\usepackage{caption} 
\usepackage{amssymb}
\usepackage{amsmath}
\usepackage{multirow}
\usepackage{algorithm}
\usepackage{algorithmic}

\usepackage{newfloat}
\usepackage{listings}
\DeclareCaptionStyle{ruled}{labelfont=normalfont,labelsep=colon,strut=off} 
\floatstyle{ruled}
\newfloat{listing}{tb}{lst}{}
\floatname{listing}{Listing}

\usepackage{booktabs}

\title{CIDER: Progressive Cell-Conditioning for Drug Synergy Prediction}
\author{
    Jixuan Peng,
    Tingfang Wu\thanks{Corresponding authors.},
    Weiran Cai\protect\footnotemark[1]
}
\affiliations{
    School of Computer Science and Technology, Soochow University\\
    20254227072@stu.suda.edu.cn, tfwu@suda.edu.cn, wrcai@suda.edu.cn
}

\begin{document}

\maketitle

\begin{abstract}
Drug synergy prediction aims to determine whether a drug pair produces synergistic effects in a specific cellular context. The task is challenging because the same drug pair may produce markedly different responses across cellular environments. Although recent methods use the target cell to adapt drug representations, drug--cell interactions, or cell-specific biological networks, cellular context is typically applied within a particular representation pathway. Less explored is how the same cellular condition can be preserved when independently encoded molecular features and relational evidence are brought into interaction. We propose CIDER, a framework that treats the target cell explicitly as a persistent conditioning variable across biological views. Intra-view cell conditioning reprograms drug features in each of the microscopic molecular and macroscopic KG-derived relational views. Cross-view cell conditioning then uses a cell-anchored summary from one view to condition the complementary view, enabling cell-mediated evidence exchange. Experiments on DrugCombDB and OncologyScreen show that CIDER consistently outperforms strong baselines in transductive and cold-start settings. Ablations further show that both view-specific cell conditioning and cell-mediated cross-view exchange contribute beyond late fusion of individually conditioned views. A literature-supported case study provides qualitative evidence for the biological plausibility of high-ranking unobserved candidates. Overall, the results highlight persistent cell conditioning of heterogeneous biological evidence as an effective strategy for robust drug synergy prediction.
\end{abstract}

\section{Introduction}

Predicting drug synergy is a fundamental problem in computational drug discovery, with direct implications for identifying effective combination therapies and reducing the cost of large-scale experimental screening~\cite{o2016unbiased,zagidullin2019drugcomb,preuer2018deepsynergy}.
Given two drugs and a cancer cell line, the goal is to determine whether their combination produces a synergistic effect in that cellular context~\cite{menden2019community,preuer2018deepsynergy}.
A central challenge is that synergy is not an intrinsic property of a drug pair: the same combination may produce markedly different responses across cell lines because its effect depends on both drug properties and the molecular state of the target cells~\cite{o2016unbiased,menden2019community,preuer2018deepsynergy}.
Cellular context should therefore govern not only how individual drugs are represented, but also how their heterogeneous biological evidence is interpreted and combined.

Deep learning methods have progressively expanded the evidence available for drug synergy prediction.
Network-based approaches model drug--target and protein--protein interactions~\cite{yang2021graphsynergy}, while molecular-graph methods encode drug structures together with cellular profiles~\cite{wang2022deepdds}.
Hypergraph models capture higher-order associations among drug combinations and cell lines~\cite{liu2022hypergraphsynergy,wu2025HERMES}, and knowledge-graph-based approaches incorporate structured relations among drugs, proteins, cell lines, and tissues~\cite{zhang2023kgansynergy,yan2025kglgansynergy}.
Recent multi-source methods further combine coarse-grained relational information with fine-grained molecular evidence~\cite{gu2025higsyn,wang2026dpsm}.
In parallel, cell-aware approaches condition drug representations, interaction patterns, or biological networks on cell-specific information~\cite{ge2025dgss,peng2025syncell}.
These developments demonstrate the complementary value of heterogeneous biological views and cellular context.

For a given drug pair, the biological relations relevant to interpreting its molecular features may vary across cell lines. Even when both molecular and relational representations are conditioned on the target cell, they may be learned independently and combined only at the prediction stage. Such late fusion limits the ability of each view to refine its representation using complementary evidence from the other. This motivates \emph{persistent cell conditioning}, in which the target cell guides both the interpretation of evidence within each view and the exchange of information across views.

To realize this principle, we propose CIDER, a framework of \textit{Cell-conditioned Intra- and Cross-view Dynamic Evidence Reconciliation}.
CIDER realizes persistent cell conditioning over two complementary scopes.
First, \emph{intra-view cell conditioning} reprograms drug features while preserving their intrinsic semantics in both the microscopic molecular and macroscopic KG-derived relational views.
Second, \emph{cross-view cell conditioning} constructs a cell-anchored summary of each view and uses it to condition the complementary view through gated evidence exchange.
The information transmitted across views therefore reflects how the same drug pair is interpreted in the target cellular environment, rather than arising from context-agnostic fusion.

We evaluate CIDER on DrugCombDB and OncologyScreen under a transductive setting and three cold-start settings: Leave-Drug-Out, Leave-Cell-Out, and Leave-Drug-Combination-Out.
CIDER consistently outperforms strong graph-based, knowledge-graph-based, cell-aware, and multimodal baselines across both datasets.
Importantly, late fusion of two intra-view-conditioned branches remains inferior to the complete model, while removing cross-view cell conditioning consistently degrades performance.
These results demonstrate that conditioning individual views alone is insufficient and support extending cellular context to cross-view evidence exchange.
A literature-supported case study further provides qualitative evidence for the biological plausibility of high-ranking unobserved drug combinations.

Our contributions are summarized as follows:
\begin{itemize}
    \item We formulate drug synergy prediction as \emph{persistent cell conditioning of heterogeneous biological evidence}, in which the target cell governs both view-specific evidence interpretation and cross-view communication.

    \item We propose CIDER, which unifies \emph{intra-view cell conditioning} of drug reprogramming and  \emph{cross-view cell conditioning} through cell-anchored, gated evidence exchange.

    \item Experiments on two benchmarks demonstrate consistent improvements under transductive and cold-start settings, while ablation studies verify the contribution of cell-mediated cross-view evidence exchange beyond late fusion of individually conditioned views.
\end{itemize}

\section{Related Work}

\subsection{Deep Learning for Drug Synergy Prediction}

Deep learning methods for drug synergy prediction learn from heterogeneous biomedical data to capture chemical, cellular, and biological-relational signals.
GraphSynergy~\cite{yang2021graphsynergy} models drug--target and protein--protein networks, while DeepDDS~\cite{wang2022deepdds} combines molecular graphs with cell-line transcriptomics.
DPASyn~\cite{nie2025dpasyn} and ResGIN-Att~\cite{song2026ResGIN-Att} further enhance drug-pair modeling through molecular interaction encoding and cross-drug attention.
Beyond pairwise relations, HypergraphSynergy~\cite{liu2022hypergraphsynergy} models higher-order drug--cell associations, and HERMES~\cite{wu2025HERMES} extends this setting with heterogeneous drug, cell-line, and disease information to improve generalization to unseen drugs.
Knowledge-graph-based approaches, including KGANSynergy~\cite{zhang2023kgansynergy} and KGLGANSynergy~\cite{yan2025kglgansynergy}, enrich drug representations with structured biological relations and local or global semantic context.
Collectively, these methods establish molecular and relational biomedical evidence as complementary sources for drug synergy prediction. This raises the question of how their complementary evidence should be interpreted and communicated under the same target cellular condition.

\subsection{Cell-Conditioned Feature Modulation}

Feature modulation adapts intermediate representations using external conditioning signals. Feature-wise Linear Modulation (FiLM)~\cite{perez2018film} provides a representative formulation by predicting feature-wise scaling and shifting parameters from a conditioning input.
This mechanism is well suited to drug synergy prediction because the same drug pair can exhibit different synergistic effects across cellular states.
Recent methods have explored cell-contextualized synergy modeling from different perspectives. DGSS~\cite{ge2025dgss} identifies cell-line-specific drug substructures and models drug--cell interaction potentials. SynCell~\cite{peng2025syncell} constructs cell-line-specific PPI subnetworks and uses contextual feature modulation to adapt drug representations to cellular environments.
These methods show that cellular state can guide context-relevant molecular patterns and drug--cell interactions, but primarily within individual representation pathways. CIDER extends this principle by conditioning both molecular and KG-derived views on the target cell and preserving this condition during cross-view exchange.

\subsection{Multimodal Fusion and Contrastive Learning}

Multimodal fusion integrates heterogeneous biological views, while contrastive learning regularizes cross-view agreement in a shared representation space.
Existing methods typically learn shared embedding spaces with contrastive objectives~\cite{wu2026esp-dti}, use cross-attention to model cross-modal interactions~\cite{yang2026drugcmf}, or incorporate knowledge-graph-enhanced representations to inject external relational context~\cite{bi2025Bi-SemDRUG, chen2025MolecBioNet}.
In drug synergy prediction, HIG-Syn~\cite{gu2025higsyn} models global drug--drug--cell relations and fine-grained substructure interactions, while DPSM-Synergy~\cite{wang2026dpsm} combines dual-path molecular feature extraction with synergy matrix enhancement.
These methods establish ways to fuse or align heterogeneous views, but leave less explored how a shared target-cell condition should organize their interaction. CIDER addresses this gap with cell-anchored cross-view exchange, while entity- and instance-level alignment preserves correspondence during training.

\begin{figure*}[!t]
\centering
\includegraphics[width=\textwidth]{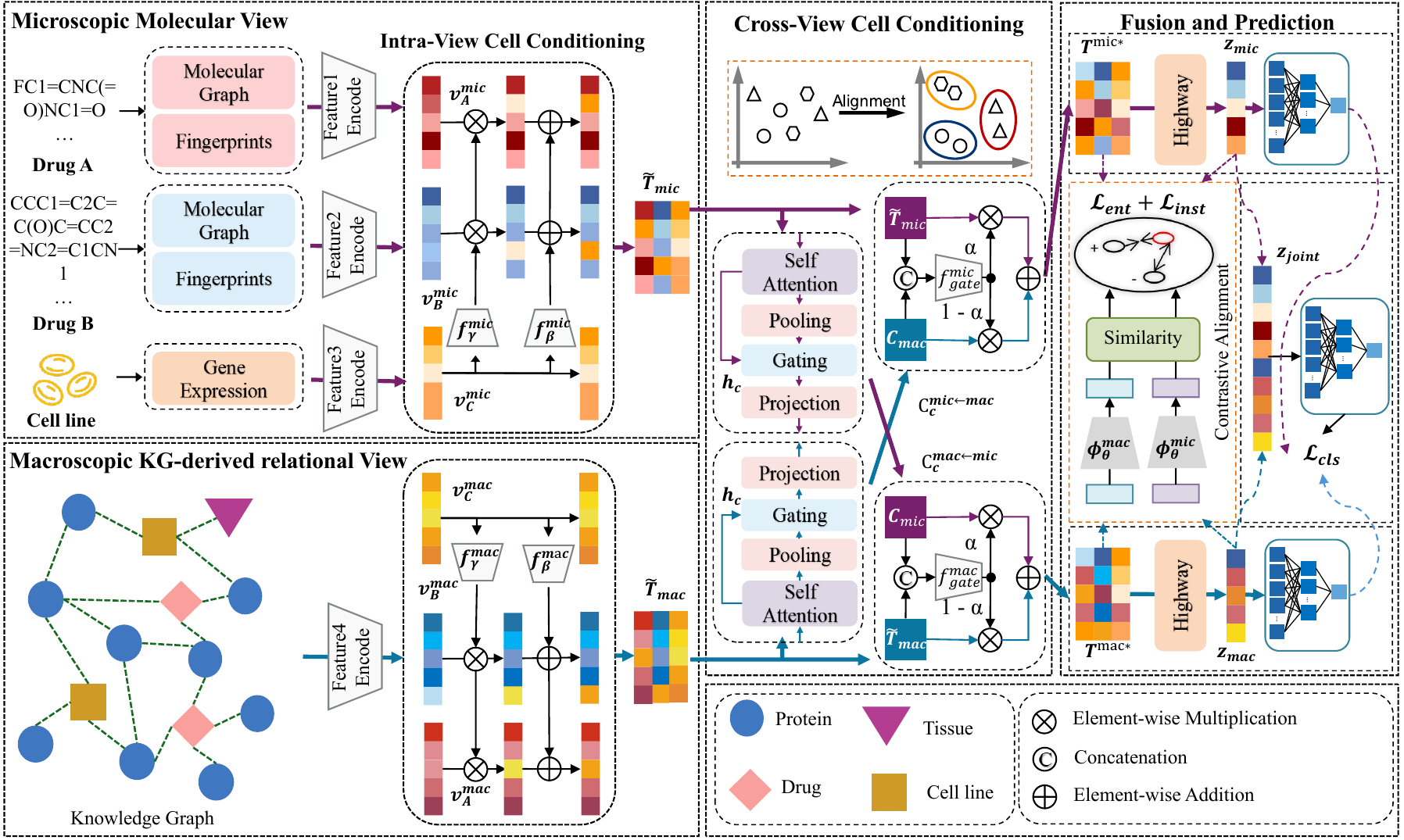}
\caption{
Overview of CIDER for persistent cell conditioning of heterogeneous biological evidence.
Given a drug-pair--cell triplet, CIDER builds a microscopic molecular view and a macroscopic KG-derived relational view.
Intra-View Cell Conditioning reprograms drug tokens with the target-cell condition in each view.
Cross-View Cell Conditioning uses self-attention to construct cell-anchored summaries and exchanges the resulting evidence between views.
The reconciled representations are fused for synergy prediction, with multi-granularity contrastive alignment regularizing cross-view consistency during training.
}
\label{fig:framework}
\end{figure*}

\section{Methodology}

\subsection{Problem Formulation and Overview}

Given two drugs $d_A$ and $d_B$ and a cancer cell line $c$, 
drug synergy prediction learns a mapping
\(F:(d_A,d_B,c)\mapsto \hat{y},\)
where $\hat{y}\in[0,1]$ is the predicted probability of synergy
and $y\in\{0,1\}$ is the ground-truth label.

We describe the same drug--drug--cell instance through two
complementary biological views. 
The \emph{microscopic view} represents molecular structures,
chemical fingerprints, and cell-line transcriptomics, whereas
the \emph{macroscopic view} represents drugs and cells through their relations in a biomedical knowledge graph.
Let $v\in\{\mathrm{mic},\mathrm{mac}\}$ index the two views and
\(
    \mathbf{T}^v=[\mathbf{v}_A^v,\mathbf{v}_B^v,\mathbf{v}_c^v]\in\mathbb{R}^{3\times D}
\)
denote the corresponding triplet tokens.

As illustrated in Fig.~\ref{fig:framework}, CIDER treats the target cell as a persistent conditioning variable that governs both the interpretation and exchange of heterogeneous biological evidence. For each microscopic or macroscopic view, \emph{intra-view cell conditioning} first reprograms the two drug tokens while preserving their intrinsic semantics. CIDER then performs \emph{cross-view cell conditioning}: self-attention contextualizes the cell-reprogrammed triplet, after which the contextualized cell token and pooled triplet representation form a cell-anchored summary. This summary is projected to condition the complementary view through gated evidence exchange. The resulting representations incorporate both view-specific evidence and complementary information interpreted under the same cellular environment. They are subsequently used for joint synergy prediction, while token- and instance-level alignment together with prediction-consistency regularization preserve cross-view correspondence and output stability during training.

\subsection{Dual-Scale Biological Evidence Encoding}

We first encode the microscopic and macroscopic inputs into a common
$D$-dimensional token space.
These encoders provide scale-specific evidence; the main contribution
of CIDER lies in how the target cell subsequently conditions its
interpretation and exchange.

\paragraph{Microscopic branch.} For each drug $d\in\{d_A,d_B\}$, we extract a molecular fingerprint $\mathbf{m}_d$ with RDKit~\cite{landrum2013rdkit} and construct a relation-aware molecular graph $\mathcal{G}_d=(\mathcal{V}_d,\mathcal{E}_d)$ from its SMILES string~\cite{weininger1988smiles}. Each node $a\in\mathcal{V}_d$ represents an atom with features adopted from DeepDDS~\cite{wang2022deepdds}, and each edge represents a chemical bond. An $L$-layer RGCN~\cite{schlichtkrull2018rgcn} encodes the graph:
\begin{equation}
    \mathbf{H}_d^{(l+1)}=
    \mathrm{RGCNConv}(\mathbf{H}_d^{(l)},\mathcal{G}_d).
\end{equation}
Global mean pooling produces $\mathbf{h}_{struct,d}\in\mathbb{R}^{D_m}$, while a projection maps $\mathbf{m}_d$ to $\mathbf{h}_{fp,d}\in\mathbb{R}^{D_m}$. We fuse them to obtain the microscopic drug token:
\begin{equation}
    \mathbf{v}_d^{mic}=
    \mathrm{MLP}_{drug}^{mic}
    ([\mathbf{h}_{struct,d};\mathbf{h}_{fp,d}])
    \in\mathbb{R}^{D}.
\end{equation}
We project the TPM-normalized CCLE transcriptomic profile~\cite{barretina2012ccle} into the same space to obtain $\mathbf{v}_c^{mic}=\mathrm{MLP}_{cell}^{mic}(\mathbf{x}_c)\in\mathbb{R}^{D}$.

\paragraph{Macroscopic branch.}
We construct a biomedical knowledge graph
$\mathcal{K}=(\mathcal{V},\mathcal{R},\mathcal{E})$ containing drugs,
cell lines, proteins, and tissues.
Its relations include drug--protein, cell--protein,
protein--protein, and cell--tissue associations.
We assign each node a fixed random vector and train the RGCN jointly with the rest of CIDER.
For each target entity $u\in\{d_A,d_B,c\}$, we obtain:
\begin{equation}
    \mathbf{v}_u^{\mathrm{mac}}
    =
    \operatorname{MLP}_{u}^{\mathrm{mac}}(\mathbf{e}_u)
    \in\mathbb{R}^{D},
    \label{eq:mac_token}
\end{equation}
where $\mathbf{e}_u$ is the corresponding RGCN output.
We then form:
\[
    \mathbf{T}^v
    =
    [\mathbf{v}_A^v,\mathbf{v}_B^v,\mathbf{v}_c^v],
    \qquad
    v\in\{mic, mac\}.
\]

\subsection{Intra-View Cell Conditioning}

Intra-view conditioning determines how drug evidence should be
interpreted under the target cellular environment. We reprogram each drug representation with the cell condition.

For each view \(v\), we use the cell-derived conditioning vector to generate view-specific affine scaling and shifting parameters that adapt each drug token \(d\in\{d_A,d_B\}\) to the target cell:
\begin{equation}
    \mathbf{v}_{d\mid c}^{v}
    =
    \mathbf{v}_d^v\odot\boldsymbol{\gamma}^v+\boldsymbol{\beta}^v.
    \label{eq:cell_affine}
\end{equation}
where the two view-specific scaling and shifting parameters $\boldsymbol{\gamma}^v=f_{\gamma}^{v}(\mathbf{s}^v)$ and $\boldsymbol{\beta}^v=f_{\beta}^{v}(\mathbf{s}^v)$, with a conditioning vector $\mathbf{s}^v=\operatorname{MLP}_{\mathrm{cond}}^{v}(\mathbf{v}_c^v)$ related to a specific cell line.
To avoid obscuring intrinsic drug semantics, we apply a residual gate to control the amount of adaptation:
\begin{align}
    \widetilde{\mathbf{v}}_d^v=
    (1-\eta_d^v)\mathbf{v}_d^v+\eta_d^v \mathbf{v}_{d\mid c}^{v},
    \label{eq:reprogrammed_drug}
\end{align}
where $\eta_d^v=f_{\mathrm{res}}^{v}([\mathbf{v}_d^v;\mathbf{s}^v])\in[0,1]$ is a regulatory coefficient. This operation follows the general principle of feature-wise
conditioning~\cite{perez2018film}, while the residual pathway
preserves stable drug-specific information.
The reprogrammed triplet is:
\begin{equation}
    \widetilde{\mathbf{T}}^v
    =
    [\widetilde{\mathbf{v}}_A^v,\widetilde{\mathbf{v}}_B^v,\mathbf{v}_c^v].
    \label{eq:reprogrammed_triplet}
\end{equation}

\subsection{Cross-View Cell Conditioning}

The two views now provide distinct cell-specific interpretations of
the same triplet.
CIDER extends the cellular condition across views by first forming a
cell-anchored summary in each view and then using that summary to
condition the complementary representation.

\paragraph{1) Cell-anchored view summary.}
Given the cell-reprogrammed triplets $\widetilde{\mathbf{T}}^v$, where
$v\in\{mic,mac\}$ and $\bar v$ denotes the complementary view, we first
apply Multi-Head Self-Attention (MHSA) to capture within-view dependencies
among the cell-conditioned drug features and the host cell line:
\begin{equation}
    \mathbf{H}^v = \mathrm{LayerNorm} \big( \widetilde{\mathbf{T}}^v + \mathrm{MHSA}(\widetilde{\mathbf{T}}^v, \widetilde{\mathbf{T}}^v, \widetilde{\mathbf{T}}^v) \big) \in \mathbb{R}^{3 \times D}.
\end{equation}
Let $\mathbf{H}^v=[\mathbf{h}_A^v,\mathbf{h}_B^v,\mathbf{h}_c^v]$, where the three tokens correspond to Drug A, Drug B, and the target cell, respectively.

Based on the intra-view cell-conditioned triplet representation, we establish an overall triplet summary:
\begin{equation}
    \bar{\mathbf{h}}^v=\operatorname{MeanPool}(\mathbf{H}^v).
    \label{eq:triplet_summary}
\end{equation}
We combine it with the updated cell token $\mathbf{h}^v_{c}$ through a
feature-wise gate:
\begin{align}
    \mathbf{g}^v_c=\mathbf{q}^v\odot \mathbf{h}^v_{c}+
    (1-\mathbf{q}^v)\odot\bar{\mathbf{h}}^v.
    \label{eq:cell_anchored_summary}
\end{align}
where $\mathbf{q}^v=f_{\mathrm{pool}}^{v}([\mathbf{h}^v_{c};\bar{\mathbf{h}}^v])
\in[0,1]^D$ is a regulatory coefficient. The representation $\mathbf{g}^v_c$ is therefore not a generic pooled feature:
$\mathbf{h}^v_{c}$ provides the cellular anchor, while $\bar{\mathbf{h}}^v$ supplies
the drug-pair evidence interpreted around that anchor.

\paragraph{2) Cell-mediated evidence exchange.}
The cross-view-conditioned representation is formed by reconciling the cell-reprogrammed triplet with a projected cell-anchored message from the opposite view:
\begin{equation}
    \mathbf{C}^{v\leftarrow\bar v}_{c}
    =
    f_{\mathrm{ctx}}^{v}(\mathbf{g}^{\bar v}_c)
    \in\mathbb{R}^{3\times D}.
    \label{eq:cross-view-message}
\end{equation}
We hence construct the cross-view-conditioned representation using the single-view conditioned triplet and the cell context from its opposite view:
\begin{equation}
    \mathbf{T}^{v*} =
(1-\boldsymbol{\alpha}^v)\odot \widetilde{\mathbf{T}}^v
+
\boldsymbol{\alpha}^v\odot \mathbf{C}_c^{v\leftarrow\bar v}.
    \label{eq:interview_conditioning}
\end{equation}
where a token-wise gate determines how much complementary evidence should be absorbed:
\begin{equation}
    \boldsymbol{\alpha}^v =
f_{\mathrm{gate}}^{v}
([\widetilde{\mathbf{T}}^v;\mathbf{C}_c^{v\leftarrow\bar v}])
\in[0,1]^{3\times 1}.
    \label{eq:cross-view-gate}
\end{equation}
Unlike context-agnostic fusion, the transmitted message reflects how
the complementary view interprets the same drug pair around the
target cell.
The gate preserves view-specific evidence when useful and introduces
the complementary cell-anchored context only where needed.

\subsection{Prediction and View Correspondence}

\paragraph{Synergy prediction.}
We flatten the reconciled entity tokens in a fixed order, $\mathbf{x}_v = \mathrm{Flatten}(\mathbf{T}^{v*}) \in \mathbb{R}^{3D}$ for $v \in \{mic, mac\}$.
A Highway network~\cite{srivastava2015highway} followed by a feed-forward projection maps each flattened triplet into a view-specific interaction representation, $\mathbf{z}_v = \psi_v(\mathbf{x}_v) \in \mathbb{R}^H$.

Two independent view-specific classifiers generate predictions: $\hat{\mathbf{y}}_v = \mathrm{softmax} \big( \mathrm{MLP}_v(\mathbf{z}_v) \big)$. We fuse both modalities by concatenating their interaction features: $\mathbf{z}_{joint} = [\mathbf{z}_{mic} ; \mathbf{z}_{mac}] \in \mathbb{R}^{2H}$. A joint fusion head yields the final prediction: $\hat{\mathbf{y}}_{joint} = \mathrm{softmax} \big( \mathrm{MLP}_{joint}(\mathbf{z}_{joint}) \big)$.

The supervised classification objective is formulated as:
\begin{equation}
    \mathcal{L}_{cls} = \ell_{ce}(\hat{\mathbf{y}}_{joint}, y) + \ell_{ce}(\hat{\mathbf{y}}_{mic}, y) + \ell_{ce}(\hat{\mathbf{y}}_{mac}, y),
\end{equation}
where $\ell_{ce}$ is the standard cross-entropy loss. At inference, only $\hat{\mathbf{y}}_{joint}$ is utilized.

\paragraph{Bi-Level alignment.} For coordinating cross-view cell conditioning, we apply bi-level alignment for drug and cell tokens at the entity level and triplet representations at the instance level. Let $\ell_{nce}(\mathbf{u},\mathbf{v})$ denote the symmetric InfoNCE loss with temperature $\tau$. Matching same sample from both views are treated as positives, while different samples are treated as negatives.

At the entity level, we project corresponding tokens from the two views into a shared contrastive space:
\begin{equation}
    \mathcal{L}_{ent}=\sum_{k\in\{d_A,d_B,c\}}
    \ell_{nce}\big(
    \phi_{ent}^{mic}(\mathbf{t}_{mic,k}^{*}),
    \phi_{ent}^{mac}(\mathbf{t}_{mac,k}^{*})
    \big).
\end{equation}
where $\mathbf{t}_{v,k}^{*}$ denotes the token of entity $k$ in the conditioned triplet representation $\mathbf{T}^{v*}$.

At the instance level, we map each view-specific interaction representation $\mathbf{z}_v$ into the contrastive space as $\mathbf{Z}_v^{inst}=\phi_{inst}^{(v)}(\mathbf{z}_v)$ and align the two triplet representations:
\begin{equation}
    \mathcal{L}_{inst}=
    \ell_{nce}(\mathbf{Z}_{mic}^{inst},\mathbf{Z}_{mac}^{inst}).
\end{equation}

\noindent\textbf{Overall Objective.} For each input triplet, two stochastic forward passes with different dropout masks produce $\hat{\mathbf{y}}_{joint}^{(1)}$ and $\hat{\mathbf{y}}_{joint}^{(2)}$. We enforce prediction consistency through the symmetric KL divergence:
\begin{equation}
    \mathcal{L}_{kl}=
    \frac{1}{2}\Big(
    D_{KL}(\hat{\mathbf{y}}_{joint}^{(1)}\parallel\hat{\mathbf{y}}_{joint}^{(2)})
    +
    D_{KL}(\hat{\mathbf{y}}_{joint}^{(2)}\parallel\hat{\mathbf{y}}_{joint}^{(1)})
    \Big).
\end{equation}

The overall objective is:
\begin{equation}
    \mathcal{L}_{total}=
    \mathcal{L}_{cls}
    +\lambda_{ent}\mathcal{L}_{ent}
    +\lambda_{inst}\mathcal{L}_{inst}
    +\lambda_{\mathrm{kl}}\mathcal{L}_{kl},
\end{equation}
where $\lambda_{ent}$, $\lambda_{inst}$, and $\lambda_{\mathrm{kl}}$ control the contributions of the auxiliary objectives.

\section{Experiments}

\subsection{Datasets and Evaluation Protocols}

We evaluate CIDER on two drug synergy benchmarks, \textbf{DrugCombDB}~\cite{liu2020drugcombdb} and \textbf{OncologyScreen}~\cite{o2016unbiased}, which differ in experimental scale and screening depth.
Following prior work~\cite{zhang2023kgansynergy}, we binarize synergy scores with a quartile-based protocol: samples in the top 25\% are treated as positive, samples in the bottom 25\% as negative, and the middle 50\% are discarded to reduce label ambiguity.
To provide macroscopic biological context, we construct a heterogeneous knowledge graph (KG) containing drug--protein, cell line--protein, protein--protein, and cell line--tissue associations. The KG contains no drug-synergy labels or relations derived from synergy outcomes.
We evaluate models under one transductive setting and three cold-start settings.
In the transductive setting, samples are split into training, validation, and test sets with a $70\%:10\%:20\%$ ratio.
In the Leave-Drug-Out (LDO), Leave-Cell-Out (LCO), and Leave-Drug-Combination-Out (LDCO) settings, drugs, cell lines, and drug combinations are partitioned into five disjoint folds, respectively. Test samples therefore contain drugs, cell lines, or drug combinations that are not observed during training.
Under LDO and LCO, we mask held-out KG nodes and their incident edges during training and validation, restoring them only for inference with the frozen RGCN.
We report accuracy (ACC), area under the receiver operating characteristic curve (AUC-ROC), and area under the precision-recall curve (AUPR).

\begin{table*}[!t]
\centering
\begingroup
\footnotesize
\setlength{\tabcolsep}{1pt}
\renewcommand{\arraystretch}{1.05}
\newcommand{\pmv}[2]{#1\,\makebox[0.57em]{\textpm}\,#2}
\newcommand{\best}[2]{\textbf{\pmv{#1}{#2}}}
\newcommand{\second}[2]{\underline{\pmv{#1}{#2}}}

\begin{tabular*}{\textwidth}{@{\extracolsep{\fill}}p{73pt}cccccc@{}}
\toprule
& \multicolumn{3}{c}{DrugCombDB} & \multicolumn{3}{c}{OncologyScreen} \\
\cmidrule(lr){2-4} \cmidrule(lr){5-7}
\textbf{Method} & \textbf{ACC} & \textbf{AUC-ROC} & \textbf{AUPR}
& \textbf{ACC} & \textbf{AUC-ROC} & \textbf{AUPR} \\
\midrule
GraphSynergy & \pmv{0.7224}{0.0039} & \pmv{0.7951}{0.0046} & \pmv{0.7810}{0.0062} & \pmv{0.7778}{0.0128} & \pmv{0.8589}{0.0123} & \pmv{0.8532}{0.0186} \\
DeepDDS-gcn & \pmv{0.7802}{0.0034} & \pmv{0.8597}{0.0032} & \pmv{0.8601}{0.0028} & \pmv{0.7653}{0.0154} & \pmv{0.8450}{0.0142} & \pmv{0.8246}{0.0110} \\
DeepDDS-gat & \pmv{0.8330}{0.0044} & \pmv{0.9110}{0.0031} & \pmv{0.9136}{0.0027} & \pmv{0.7763}{0.0187} & \pmv{0.8553}{0.0137} & \pmv{0.8378}{0.0133} \\
HypergraphSynergy & \pmv{0.8214}{0.0033} & \pmv{0.8938}{0.0034} & \pmv{0.9052}{0.0033} & \pmv{0.8371}{0.0157} & \pmv{0.9218}{0.0070} & \pmv{0.9153}{0.0120} \\
KGANSynergy & \pmv{0.8503}{0.0046} & \pmv{0.9263}{0.0032} & \pmv{0.9278}{0.0041} & \pmv{0.8577}{0.0172} & \pmv{0.9361}{0.0123} & \pmv{0.9375}{0.0108} \\
DGSS & \pmv{0.8288}{0.0040} & \pmv{0.9078}{0.0023} & \pmv{0.9103}{0.0037} & \pmv{0.7835}{0.0202} & \pmv{0.8659}{0.0135} & \pmv{0.8496}{0.0196} \\
KGLGANSynergy & \second{0.8581}{0.0018} & \second{0.9324}{0.0021} & \second{0.9336}{0.0027} & \pmv{0.8597}{0.0190} & \pmv{0.9339}{0.0139} & \second{0.9380}{0.0162} \\
HIG-Syn & \pmv{0.8375}{0.0033} & \pmv{0.9131}{0.0017} & \pmv{0.9102}{0.0012} & \second{0.8716}{0.0153} & \pmv{0.9330}{0.0098} & \pmv{0.9320}{0.0137} \\
DPSM-Synergy & \pmv{0.8428}{0.0041} & \pmv{0.9180}{0.0036} & \pmv{0.9209}{0.0029} & \pmv{0.8686}{0.0223} & \second{0.9413}{0.0104} & \pmv{0.9363}{0.0107} \\
\textbf{CIDER (Ours)} & \best{0.8900}{0.0039} & \best{0.9517}{0.0014} & \best{0.9513}{0.0015} & \best{0.9013}{0.0056} & \best{0.9593}{0.0060} & \best{0.9542}{0.0107} \\
\bottomrule
\end{tabular*}
\endgroup

\caption{The results of the proposed model and baselines on two datasets. Bold indicates the best performance, and underline indicates the second best for each metric.}
\label{tab:main_results}
\end{table*}

\begin{figure*}[t]
\centering
\includegraphics[width=\textwidth]{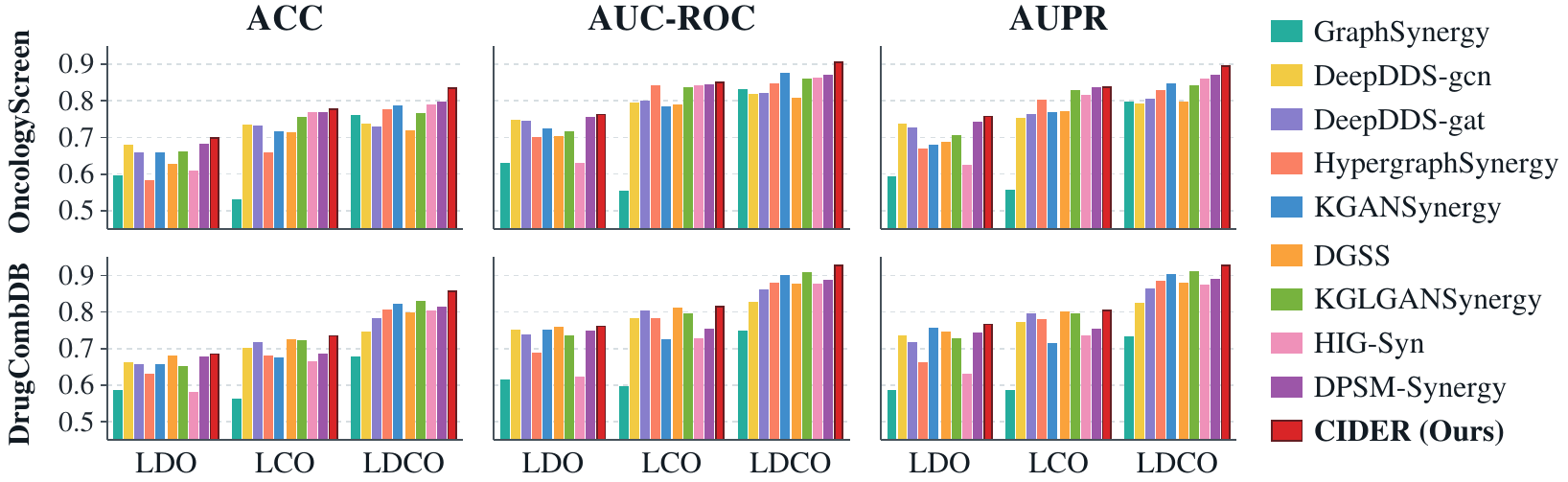}
\caption{Cold-start performance on OncologyScreen and DrugCombDB under LDO, LCO and LDCO settings.}
\label{fig:cold_start_bar}
\end{figure*}


\begin{table*}[!t]
\centering
\footnotesize
\setlength{\tabcolsep}{2pt}
\renewcommand{\arraystretch}{1.06}
\newcommand{\pmv}[2]{#1\,\makebox[0.57em]{\textpm}\,#2}
\newcommand{\bestpmv}[2]{\textbf{\pmv{#1}{#2}}}

\begin{tabular*}{\textwidth}{@{\extracolsep{\fill}}p{73pt}cccccc@{}}
\toprule
& \multicolumn{3}{c}{DrugCombDB} & \multicolumn{3}{c}{OncologyScreen} \\
\cmidrule(lr){2-4} \cmidrule(lr){5-7}
\textbf{Variant}
& \textbf{ACC} & \textbf{AUC-ROC} & \textbf{AUPR}
& \textbf{ACC} & \textbf{AUC-ROC} & \textbf{AUPR} \\
\midrule
\textbf{CIDER (Ours)}
& \bestpmv{0.8900}{0.0039}
& \bestpmv{0.9517}{0.0014}
& \bestpmv{0.9513}{0.0015}
& \bestpmv{0.9013}{0.0056}
& \bestpmv{0.9593}{0.0060}
& \bestpmv{0.9542}{0.0107} \\
\midrule
w/o Ent-CA
& \pmv{0.8829}{0.0033} & \pmv{0.9432}{0.0030} & \pmv{0.9436}{0.0024}
& \pmv{0.8926}{0.0088} & \pmv{0.9504}{0.0072} & \pmv{0.9470}{0.0050} \\
w/o Inst-CA
& \pmv{0.8848}{0.0028} & \pmv{0.9437}{0.0021} & \pmv{0.9443}{0.0020}
& \pmv{0.8912}{0.0103} & \pmv{0.9492}{0.0038} & \pmv{0.9479}{0.0063} \\
w/o Intra-CC
& \pmv{0.8820}{0.0037} & \pmv{0.9413}{0.0022} & \pmv{0.9421}{0.0026}
& \pmv{0.8889}{0.0037} & \pmv{0.9434}{0.0033} & \pmv{0.9420}{0.0032} \\
w/o Cross-CC
& \pmv{0.8809}{0.0019} & \pmv{0.9415}{0.0031} & \pmv{0.9416}{0.0030}
& \pmv{0.8893}{0.0087} & \pmv{0.9417}{0.0037} & \pmv{0.9360}{0.0067} \\
Mac + Intra-CC
& \pmv{0.8774}{0.0025} & \pmv{0.9395}{0.0026} & \pmv{0.9397}{0.0040}
& \pmv{0.8500}{0.0193} & \pmv{0.9132}{0.0191} & \pmv{0.9031}{0.0371} \\
Mic + Intra-CC
& \pmv{0.7904}{0.0045} & \pmv{0.8728}{0.0025} & \pmv{0.8736}{0.0032}
& \pmv{0.7758}{0.0171} & \pmv{0.8527}{0.0183} & \pmv{0.8403}{0.0302} \\
Dual + Intra-CC
& \pmv{0.8784}{0.0037} & \pmv{0.9401}{0.0031} & \pmv{0.9405}{0.0048}
& \pmv{0.8849}{0.0130} & \pmv{0.9408}{0.0089} & \pmv{0.9350}{0.0132} \\
w/o Consistency
& \pmv{0.8816}{0.0041} & \pmv{0.9424}{0.0022} & \pmv{0.9447}{0.0025}
& \pmv{0.8947}{0.0053} & \pmv{0.9518}{0.0060} & \pmv{0.9481}{0.0085} \\
\bottomrule
\end{tabular*}

\caption{Ent-CA and Inst-CA denote entity-level and instance-level contrastive alignment. w/o Intra-CC removes the Intra-View Cell Conditioning module. w/o Cross-CC removes the Cross-View Cell Conditioning module. Mac + Intra-CC and Mic + Intra-CC retain only the macroscopic and microscopic branch, respectively, together with Intra-View Cell Conditioning. Dual + Intra-CC late-fuses two intra-view-conditioned branches without Cross-View Cell Conditioning or cross-view alignment.}
\label{tab:ablation}
\end{table*}

\subsection{Baselines and Implementation Details}

We compare CIDER with eight representative baselines spanning graph-based, knowledge-graph-based, cell-conditioned, and multimodal drug synergy methods: GraphSynergy~\cite{yang2021graphsynergy}, DeepDDS~\cite{wang2022deepdds}, HypergraphSynergy~\cite{liu2022hypergraphsynergy}, KGANSynergy~\cite{zhang2023kgansynergy}, DGSS~\cite{ge2025dgss}, KGLGANSynergy~\cite{yan2025kglgansynergy}, HIG-Syn~\cite{gu2025higsyn}, and DPSM-Synergy~\cite{wang2026dpsm}. CIDER is implemented in PyTorch and trained on an NVIDIA GeForce RTX 3090 Ti using Adam with OneCycleLR, a maximum learning rate of $1\times10^{-3}$, weight decay of $1\times10^{-4}$, and a batch size of 768. Training runs for at most 600 epochs with early stopping patience of 70. We use official baseline implementations when available; otherwise, we reproduce the reported settings and tune only the learning rate and batch size on the validation set. All methods are evaluated on five-fold splits with the same random seed (2025) under both transductive and cold-start protocols, and we report the mean and standard deviation across the five folds.

\subsection{Main Results}

Table~\ref{tab:main_results} reports transductive performance on DrugCombDB and OncologyScreen. CIDER ranks first on all metrics for both datasets. On DrugCombDB, CIDER improves ACC, AUC-ROC, and AUPR over the best-performing baseline for each metric by 3.19, 1.93, and 1.77 percentage points, respectively. The corresponding margins on OncologyScreen are 2.97, 1.80, and 1.62 percentage points. These improvements are consistent across both benchmarks and all three metrics, indicating that CIDER's advantage is not confined to a single dataset or evaluation criterion.

The gains cannot be attributed solely to incorporating cellular context, as several competitive baselines already model cell-specific drug representations, drug--cell interactions, or biological networks. The remaining challenge is to coordinate microscopic molecular evidence and macroscopic KG-derived relational evidence after both have been grounded in the same cell state. CIDER addresses this challenge through intra-view cell conditioning, cross-view cell conditioning via cell-mediated evidence exchange, and multi-granularity alignment. Its advantage over cell-aware, KG-based, and multimodal baselines is consistent with the value of persistent cell conditioning across both within-view interpretation and cross-view exchange; the following ablation study further quantifies the contribution of each stage.

\subsection{Cold-Start Evaluation}

To assess whether CIDER generalizes beyond observed drugs, cells, and drug combinations, we evaluate it under Leave-Drug-Out (LDO), Leave-Cell-Out (LCO), and Leave-Drug-Combination-Out (LDCO) settings on both benchmarks. As shown in Figure~\ref{fig:cold_start_bar}, CIDER achieves the best overall performance across the two datasets and the three cold-start settings.

The three protocols examine complementary forms of generalization. LDO requires the model to transfer to drugs that are not observed during training, LCO evaluates transfer to unseen cellular environments, and LDCO tests whether the learned representations remain effective for unseen drug-pair combinations. Among these settings, LDO presents the most stringent challenge for CIDER, as its scores are lower than those obtained under LCO and LDCO on both datasets. Nevertheless, CIDER achieves the leading result for every LDO metric, indicating that its learned representations retain useful information when the model encounters previously unseen drugs.

The LCO results are more mixed and show smaller margins, especially on OncologyScreen, indicating that generalizing to unseen cell lines remains challenging. Nevertheless, CIDER maintains the strongest overall performance under LCO, suggesting that cell-conditioned modeling provides meaningful support for unseen-cell transfer. Meanwhile, the strong LDCO performance indicates that the learned drug representations remain useful when the model encounters new drug-pair combinations.


\begin{figure}[!t]
\centering
\includegraphics[width=\columnwidth]{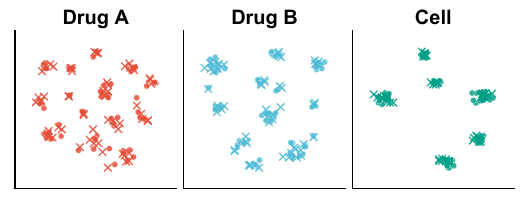}
\caption{Cross-view entity consistency between microscopic and macroscopic representations. Circles and crosses denote microscopic and macroscopic views, respectively.}
\label{fig:entity_consistency}
\end{figure}

\begin{table}[t]
\centering
\small
\setlength{\tabcolsep}{3.2pt}    
\begin{tabular}{llll}
\toprule
Cell line/Tissue & Drug A & Drug B & PMID \\
\midrule
DLD1/Large intestine & 5-FU & SN-38 & 18196580 \\
A375/Skin & Metformin & Paclitaxel & 31321352 \\
KPL1/Breast & Metformin & Topotecan & 30102470 \\
SW620/Large intestine & Vinblastine & Topotecan & 11592339 \\
MDAMB436/Breast & Metformin & Doxorubicin & 41855718 \\
\bottomrule
\end{tabular}
\caption{High-ranking unobserved candidates with supporting PubMed evidence.}
\label{tab:case_study}
\end{table}

\subsection{Ablation Study}

Table~\ref{tab:ablation} evaluates the persistent cell-conditioning design of CIDER on DrugCombDB and OncologyScreen. The ablations examine both the contribution of individual conditioning components and the role of each biological view.

The view-configuration results show that the two views provide complementary evidence. Mac + Intra-CC provides a stronger standalone signal than Mic + Intra-CC, while Dual + Intra-CC improves all three metrics over either single-view setting on both datasets. The gain is particularly pronounced on OncologyScreen, where combining the microscopic view with the macroscopic KG-derived relational context substantially improves the late-fusion model. Thus, in these experiments, the microscopic branch is substantially less effective in isolation but provides complementary information when combined with the macroscopic branch.

However, combining two views through late fusion is still insufficient. Relative to Dual + Intra-CC, full CIDER improves ACC by 1.16 and 1.64 percentage points on DrugCombDB and OncologyScreen, respectively. Removing Cross-View Cell Conditioning also consistently reduces all metrics, showing that cell-conditioned views require cross-view conditioning beyond late fusion or alignment alone. Removing Intra-View Cell Conditioning also reduces performance, especially on OncologyScreen, confirming the importance of view-specific adaptation to the target cell state. Finally, w/o Ent-CA, w/o Inst-CA, and w/o Consistency all reduce performance, indicating that these objectives stabilize entity-level, triplet-level, and predictive agreement after cross-view conditioning. Overall, the results support preserving target-cell conditioning from view-specific adaptation to cross-view evidence exchange, with alignment and consistency regularization stabilizing the resulting representations.

\subsection{Visualization of Cross-View Correspondence}

To further examine whether CIDER preserves cross-view correspondence, we visualize the projected entity embeddings of Drug A, Drug B, and the cell line in Figure~\ref{fig:entity_consistency}. The two views show similar local organization across all three entity types, with corresponding microscopic and macroscopic embeddings remaining close while preserving view-specific variation. This qualitative pattern is consistent with improved cross-view coordination, rather than providing a standalone quantitative measure of representation alignment.

\subsection{Case Study}

We construct the OncologyScreen candidate set by enumerating drug--drug--cell triples from the processed drug and cell-line space, excluding every drug pair observed in OncologyScreen. The remaining unobserved candidates are ranked by the trained CIDER model. For each candidate reported in Table~\ref{tab:case_study}, we manually examine PubMed for published evidence for the drug pair in the matched or a biologically related cancer context. The table presents the reported high-ranking candidates and their supporting PMIDs.

These cases span distinct drug combinations and cancer contexts. The large-intestine candidate combines 5-FU with SN-38~\cite{5fusn38}. The remaining metformin-based candidates combine metformin with paclitaxel in A375 skin cells~\cite{Ko201931321352}, with topotecan in KPL1 breast cells~\cite{Banala201830102470}, and with doxorubicin in MDAMB436 breast cells~\cite{GmezPozo202641855718}. CIDER also identifies vinblastine with topotecan in SW620 large-intestine cells~\cite{Bahadori200111592339}. Together, these literature-supported examples suggest that CIDER can rank unobserved candidates across diverse drug mechanisms and tumor contexts. They do not constitute experimental validation of the predicted synergies.

\section{Conclusion}

We proposed CIDER, a framework for persistent cell conditioning in drug synergy prediction. CIDER combines intra-view cell conditioning, cross-view cell conditioning through cell-mediated evidence exchange, and multi-granularity contrastive alignment. Experiments on DrugCombDB and OncologyScreen show consistent gains in both transductive and cold-start settings, while ablation analyses verify the complementary roles of context adaptation, cross-view evidence exchange, and representation-level regularization. A literature-supported case study provides qualitative support for the biological plausibility of high-ranking unobserved candidates. These results suggest that drug synergy prediction can benefit from treating cell-conditioned molecular and KG-derived evidence as complementary representations that should be interpreted within and exchanged across views under the target cellular condition, rather than merely fused.

\section*{Acknowledgments}
This work was supported by the National Natural Science Foundation of China
(Grant No.~62572334), the Jiangsu Major Science and Technology Special Fund for
Innovative Biologics (Grant No.~BG2025062), the Basic Research Program of Jiangsu
(Grant No.~BK20255001), the Excellence Fund of Soochow University
(Grant No.~NH11802725), and the SU-Humanson Joint Project on Intelligent Pharmacology
(Grant No.~H250106).

\bibliography{aaai2027}

@article{liu2020drugcombdb,
  title={DrugCombDB: a comprehensive database of drug combinations toward the discovery of combinatorial therapy},
  author={Liu, Hui and Zhang, Wenhao and Zou, Bo and Wang, Jinxian and Deng, Yuanyuan and Deng, Lei},
  journal={Nucleic acids research},
  volume={48},
  number={D1},
  pages={D871--D881},
  year={2020},
  publisher={Oxford University Press}
}

@article{landrum2013rdkit,
  title={{RDKit}: cheminformatics and machine learning software},
  author={Landrum, Gregory and others},
  journal={RDKit Org},
  volume={232},
  year={2013}
}

@article{wang2022deepdds,
  title={{DeepDDS}: deep graph neural network with attention mechanism to predict synergistic drug combinations},
  author={Wang, Jinxian and Liu, Xuejun and Shen, Siyuan and Deng, Lei and Liu, Hui},
  journal={Briefings in Bioinformatics},
  volume={23},
  number={1},
  pages={bbab390},
  year={2022},
  publisher={Oxford University Press}
}

@article{barretina2012ccle,
  title={The {Cancer Cell Line Encyclopedia} enables predictive modelling of anticancer drug sensitivity},
  author={Barretina, Jordi and Caponigro, Giordano and Stransky, Nicolas and Venkatesan, Kavitha and Margolin, Adam A and Kim, Sungjoon and Wilson, Christopher J and Leh\'{a}r, Joseph and Kryukov, Gregory V and Sonkin, Dmitriy and others},
  journal={Nature},
  volume={483},
  number={7391},
  pages={603--607},
  year={2012},
  publisher={Nature Publishing Group UK London}
}

@article{yang2021graphsynergy,
  title={{GraphSynergy}: a network-inspired deep learning model for anticancer drug combination prediction},
  author={Yang, Jiannan and Xu, Zhongzhi and Wu, William Ka Kei and Chu, Qian and Zhang, Qingpeng},
  journal={Journal of the American Medical Informatics Association},
  volume={28},
  number={11},
  pages={2336--2345},
  year={2021},
  publisher={Oxford University Press}
}

@article{zhang2023kgansynergy,
  title={{KGANSynergy}: knowledge graph attention network for drug synergy prediction},
  author={Zhang, Ge and Gao, Zhijie and Yan, Chaokun and Wang, Jianlin and Liang, Wenjuan and Luo, Junwei and Luo, Huimin},
  journal={Briefings in Bioinformatics},
  volume={24},
  number={3},
  pages={bbad167},
  year={2023},
  publisher={Oxford University Press}
}

@article{yan2025kglgansynergy,
  title={{KGLGANSynergy}: knowledge graph-based local and global attention network for drug synergy prediction},
  author={Yan, Chaokun and Chu, Menglei and Zhang, Ge and Fang, Caili and Liu, Nian and Luo, Huimin},
  journal={Journal of Translational Medicine},
  year={2025},
  publisher={Springer}
}

@article{gu2025higsyn,
  title={{HIG-Syn}: a hypergraph and interaction-aware multigranularity network for predicting synergistic drug combinations},
  author={Gu, Yuexi and Zu, Jian and Sun, Yongheng and Zhang, Louxin},
  journal={Bioinformatics},
  volume={41},
  number={Supplement\_1},
  pages={i86--i95},
  year={2025},
  publisher={Oxford University Press}
}

@article{liu2022hypergraphsynergy,
  title={Multi-way relation-enhanced hypergraph representation learning for anti-cancer drug synergy prediction},
  author={Liu, Xuan and Song, Congzhi and Liu, Shichao and Li, Menglu and Zhou, Xionghui and Zhang, Wen},
  journal={Bioinformatics},
  volume={38},
  number={20},
  pages={4782--4789},
  year={2022},
  publisher={Oxford University Press}
}

@article{weininger1988smiles,
  title={SMILES, a chemical language and information system. 1. Introduction to methodology and encoding rules},
  author={Weininger, David},
  journal={Journal of chemical information and computer sciences},
  volume={28},
  number={1},
  pages={31--36},
  year={1988},
  publisher={ACS Publications}
}

@article{ge2025dgss,
  title={DGSS: a dynamic interaction graph neural network with specific substructure awareness for drug synergy prediction},
  author={Ge, Jingyang and Han, Peifu and Xu, Ruiqi and Wang, Shuang and Li, Mao and Song, Tao},
  journal={Journal of Chemical Information and Modeling},
  volume={65},
  number={19},
  pages={10549--10560},
  year={2025},
  publisher={ACS Publications}
}

@article{wang2026dpsm,
  title={DPSM-Synergy: A Dual-Path Feature Extraction and Synergy Matrix Enhancement Method for Anti-Cancer Drug Synergy Prediction},
  author={Wang, Jinlong and An, Wensheng and Hang, Huaibin and Zhang, Ciao and Zhang, Yuanyuan},
  journal={Journal of Chemical Information and Modeling},
  volume={66},
  number={5},
  pages={2941--2950},
  year={2026},
  publisher={ACS Publications}
}

@article{5fusn38,
author = {Nakajima, Takako Eguchi and Yasunaga, Masahiro and Kano, Yasuhiko and Koizumi, Fumiaki and Kato, Ken and Hamaguchi, Tetsuya and Yamada, Yasuhide and Shirao, Kuniaki and Shimada, Yasuhiro and Matsumura, Yasuhiro},
title = {Synergistic antitumor activity of the novel SN-38-incorporating polymeric micelles, NK012, combined with 5-fluorouracil in a mouse model of colorectal cancer, as compared with that of irinotecan plus 5-fluorouracil},
journal = {International Journal of Cancer},
volume = {122},
number = {9},
pages = {2148-2153},
doi = {https://doi.org/10.1002/ijc.23381},
url = {https://onlinelibrary.wiley.com/doi/abs/10.1002/ijc.23381},
eprint = {https://onlinelibrary.wiley.com/doi/pdf/10.1002/ijc.23381},
year = {2008}
}

@article{Ko201931321352,
  title={Synergistic Enhancement of Paclitaxel-induced Inhibition of Cell Growth by Metformin in Melanoma Cells},
  author={Gi-Jun Ko and Taehyung Kim and Eunjeong Ko and Deokbae Park and Youngki Lee},
  journal={Development \& Reproduction},
  year={2019},
  volume={23},
  pages={119 - 128},
  url={https://api.semanticscholar.org/CorpusID:197537558}
}

@article{Banala201830102470,
  title={Synchronized Ratiometric Codelivery of Metformin and Topotecan through Engineered Nanocarrier Facilitates In Vivo Synergistic Precision Levels at Tumor Site},
  author={Venkatesh Teja Banala and Shweta Sharma and Prity Barnwal and Sandeep Urandur and Ravi Shukla and Naseer Ahmad and Naresh Mittapelly and Gitu Pandey and Monika Dwivedi and Navodayam Kalleti and Kalyan Mitra and Srikanta Kumar Rath and Ritu Trivedi and Prabhat Ranjan Mishra},
  journal={Advanced Healthcare Materials},
  year={2018},
  volume={7},
  url={https://api.semanticscholar.org/CorpusID:51968955}
}

@article{Bahadori200111592339,
  title={Synergistic interaction between topotecan and microtubule-interfering agents},
  author={Hamid R. Bahadori and Mark R. Green and Carlo Vittorio Catapano},
  journal={Cancer Chemotherapy and Pharmacology},
  year={2001},
  volume={48},
  pages={188-196},
  url={https://api.semanticscholar.org/CorpusID:28468283}
}

@article{GmezPozo202641855718,
  title={Metformin enhances response to chemotherapy combined with immunotherapy in a triple negative breast cancer in vivo model.},
  author={Angelo G{\'a}mez-Pozo and Luz Vega-Clemente and Luc{\'i}a Trilla-Fuertes and Elena L{\'o}pez-Camacho and Fernando Becerril-G{\'o}mez and David Alonso-Mart{\'i}n and Roc{\'i}o L{\'o}pez-Vacas and Pedro Lalanda-Delgado and Pilar Zamora and Mariano Garc{\'i}a-Arranz and Juan {\'A}ngel Fresno Vara and Enrique Espinosa},
  journal={Biomedicine \& pharmacotherapy = Biomedecine \& pharmacotherapie},
  year={2026},
  volume={198},
  pages={
          119248
        },
  url={https://api.semanticscholar.org/CorpusID:286682738}
}

@article{o2016unbiased,
  title={An unbiased oncology compound screen to identify novel combination strategies},
  author={O'Neil, Jennifer and Benita, Yair and Feldman, Igor and Chenard, Melissa and Roberts, Brian and Liu, Yaping and Li, Jing and Kral, Astrid and Lejnine, Serguei and Loboda, Andrey and others},
  journal={Molecular cancer therapeutics},
  volume={15},
  number={6},
  pages={1155--1162},
  year={2016},
  publisher={American Association for Cancer Research}
}

@article{zagidullin2019drugcomb,
  title={DrugComb: an integrative cancer drug combination data portal},
  author={Zagidullin, Bulat and Aldahdooh, Jehad and Zheng, Shuyu and Wang, Wenyu and Wang, Yinyin and Saad, Joseph and Malyutina, Alina and Jafari, Mohieddin and Tanoli, Ziaurrehman and Pessia, Alberto and others},
  journal={Nucleic acids research},
  volume={47},
  number={W1},
  pages={W43--W51},
  year={2019},
  publisher={Oxford University Press}
}

@article{preuer2018deepsynergy,
  title={DeepSynergy: predicting anti-cancer drug synergy with deep learning},
  author={Preuer, Kristina and Lewis, Richard PI and Hochreiter, Sepp and Bender, Andreas and Bulusu, Krishna C and Klambauer, G{\"u}nter},
  journal={Bioinformatics},
  volume={34},
  number={9},
  pages={1538--1546},
  year={2018},
  publisher={Oxford University Press}
}

@article{menden2019community,
  title={Community assessment to advance computational prediction of cancer drug combinations in a pharmacogenomic screen},
  author={Menden, Michael P and Wang, Dennis and Mason, Mike J and Szalai, Bence and Bulusu, Krishna C and Guan, Yuanfang and Yu, Thomas and Kang, Jaewoo and Jeon, Minji and Wolfinger, Russ and others},
  journal={Nature communications},
  volume={10},
  number={1},
  pages={2674},
  year={2019},
  publisher={Nature Publishing Group UK London}
}

@article{song2026ResGIN-Att,
  title={Drug Synergy Prediction via Residual Graph Isomorphism Networks and Attention Mechanisms},
  author={Song, Jiyan and Wang, Wenyang and Yan, Chengcheng and Han, Zhiquan and Zhao, Feifei},
  journal={arXiv preprint arXiv:2604.21473},
  year={2026}
}

@article{nie2025dpasyn,
  title={DPASyn: Mechanism-Aware Drug Synergy Prediction via Dual Attention and Precision-Aware Quantization},
  author={Nie, Yuxuan and Song, Yutong and Yang, Jinjie and Song, Yupeng and Zhou, Yujue and Peng, Hong},
  journal={arXiv preprint arXiv:2505.19144},
  year={2025}
}

@article{peng2025syncell,
  title={SynCell: Contextualized Drug Synergy Prediction},
  author={Peng, Keqin and Su, Guangxin and Shi, Qinshan and Gao, Shuai and Wang, Ren and Chen, Can and Wen, Jun},
  journal={arXiv preprint arXiv:2511.17695},
  year={2025}
}

@article{wu2025HERMES,
  title={Heterogeneous entity representation for medicinal synergy prediction},
  author={Wu, Jiawei and Wen, Jun and Yan, Mingyuan and Dong, Anqi and Gao, Shuai and Wang, Ren and Chen, Can},
  journal={Bioinformatics},
  volume={41},
  number={1},
  pages={btae750},
  year={2025},
  publisher={Oxford University Press}
}

@inproceedings{perez2018film,
  title={Film: Visual reasoning with a general conditioning layer},
  author={Perez, Ethan and Strub, Florian and De Vries, Harm and Dumoulin, Vincent and Courville, Aaron},
  booktitle={Proceedings of the AAAI conference on artificial intelligence},
  volume={32},
  year={2018}
}

@inproceedings{schlichtkrull2018rgcn,
  title={Modeling relational data with graph convolutional networks},
  author={Schlichtkrull, Michael and Kipf, Thomas N and Bloem, Peter and Van Den Berg, Rianne and Titov, Ivan and Welling, Max},
  booktitle={European semantic web conference},
  pages={593--607},
  year={2018},
  organization={Springer}
}

@article{srivastava2015highway,
  title={Training very deep networks},
  author={Srivastava, Rupesh K and Greff, Klaus and Schmidhuber, J{\"u}rgen},
  journal={Advances in neural information processing systems},
  volume={28},
  year={2015}
}

@inproceedings{wu2026esp-dti,
  title={Generalizable Drug--Target Interaction Prediction via ESM-2 Representations and Progressive Contrastive Curriculum Learning},
  author={Wu, Qianyang and Lv, Jingwei and Zhang, Zilong and Cui, Feifei},
  booktitle={Proceedings of the AAAI Conference on Artificial Intelligence},
  volume={40},
  pages={1276--1284},
  year={2026}
}

@inproceedings{yang2026drugcmf,
  title={Bridging the modality reliability gap in drug-target interaction prediction via a confidence-aware multimodal fusion framework},
  author={Yang, Jie and Zhang, Junxiong and Qian, Kun and Yang, Qingyu and Li, Weikai and Cheng, Zhen},
  booktitle={Proceedings of the AAAI Conference on Artificial Intelligence},
  volume={40},
  pages={27529--27537},
  year={2026}
}

@article{bi2025Bi-SemDRUG,
  title={Subgraph-Focused Biomedical Knowledge Embedding with Bi-Semantic Encoder for Multi-Type Drug-Drug Interaction Prediction},
  author={Bi, Xiangpeng and Ma, Wenjian and Jiang, Huasen and Cai, Qing and Nie, Jie and Wei, Zhiqiang and Zhang, Shugang},
  journal={Information Fusion},
  pages={104109},
  year={2025},
  publisher={Elsevier}
}

@inproceedings{chen2025MolecBioNet,
  title={Towards Interpretable Drug-Drug Interaction Prediction: A Graph-Based Approach with Molecular and Network-Level Explanations},
  author={Chen, Mengjie and Zhang, Ming and Qu, Cunquan},
  booktitle={Proceedings of the 31st ACM SIGKDD Conference on Knowledge Discovery and Data Mining V. 2},
  pages={203--214},
  year={2025}
}

\end{document}